\documentclass[letterpaper]{article} % DO NOT CHANGE THIS
\usepackage{aaai2027}  % DO NOT CHANGE THIS
\usepackage[hyphens]{url}  % DO NOT CHANGE THIS
\usepackage{graphicx} % DO NOT CHANGE THIS
\usepackage{natbib}  % DO NOT CHANGE THIS AND DO NOT ADD ANY OPTIONS TO IT
\usepackage{caption} % DO NOT CHANGE THIS AND DO NOT ADD ANY OPTIONS TO IT
\usepackage{algorithm}
\usepackage{algorithmic}

\usepackage{newfloat}
\usepackage{listings}
\DeclareCaptionStyle{ruled}{labelfont=normalfont,labelsep=colon,strut=off} % DO NOT CHANGE THIS
\floatstyle{ruled}
\newfloat{listing}{tb}{lst}{}
\floatname{listing}{Listing}

\usepackage{booktabs}
\usepackage{array}
\usepackage{multirow}
\usepackage{tabularx}
\usepackage{makecell}

\newcolumntype{D}{>{\centering\arraybackslash}p{0.14\columnwidth}}
\newcolumntype{M}{>{\centering\arraybackslash}p{0.13\columnwidth}}
\newcolumntype{Y}{>{\centering\arraybackslash}X}
\usepackage{amssymb}
\usepackage{amsmath} 
\newcommand{\method}{SAFE}

\title{SAFE: A Shared-Anchored Framework with Reliable Residual Correction for Incomplete Multimodal Learning}
\author{
    Jiange Wang\textsuperscript{\rm 1},
    Xueqing Yu\textsuperscript{\rm 1},
    Zihan Xu\textsuperscript{\rm 4},
    Yinan Luo\textsuperscript{\rm 1,5},
    Canran Cui\textsuperscript{\rm 6},
    Tingting Jiang\textsuperscript{\rm 1,2,3}\corresponding
}
\affiliations{
    \textsuperscript{\rm 1}National Engineering Research Center of Visual Technology, State Key Laboratory for Multimedia Information Processing,\\
    School of Computer Science, Peking University\\
    \textsuperscript{\rm 2}National Biomedical Imaging Center, Peking University\\
    \textsuperscript{\rm 3}Beijing Key Laboratory of Innovative \& Transformable Warning and Intervention Technologies for Drug-Resistant Pathogens\\
    \textsuperscript{\rm 4}Yuanpei College, Peking University\\
    \textsuperscript{\rm 5}School of Electronics Engineering and Computer Science, Peking University\\
    \textsuperscript{\rm 6}International Curriculum Center, The High School Affiliated to Renmin University of China\\
    \{wangjiange26, 2300017412, 2400013128\}@stu.pku.edu.cn,
    \{yuxueqing, ttjiang\}@pku.edu.cn, cuicanran@outlook.com
}

\begin{document}

\maketitle

\begin{abstract}
Incomplete multimodal learning aims to maintain robust prediction under arbitrary patterns of missing modalities. Existing imputation-based methods may reconstruct plausible yet sample-inconsistent modality-specific evidence, while imputation-free methods often face a trade-off between representation robustness and the preservation of complementary information. To address this challenge, we propose \textbf{SAFE}, a \textbf{S}hared-\textbf{A}nchored \textbf{F}ram\textbf{E}work that disentangles each modality into shared and specific representations with asymmetric predictive roles. Shared representations are aggregated into a stable prediction anchor, whereas specific representations serve as complementary residual corrections. When a modality is missing, SAFE estimates only its transferable shared representation from the observed modalities and omits the unavailable specific component. Residual corrections derived from observed specific representations are selectively incorporated through a shared-guided reliable fusion mechanism with a correction reliability constraint. This design preserves a stable prediction pathway across missing patterns while retaining reliable complementary evidence. Extensive experiments on multimodal classification and segmentation benchmarks demonstrate consistent improvements across both complete and incomplete settings.
\end{abstract}

\section{Introduction}

Multimodal learning integrates information from heterogeneous modalities to exploit cross-modal relationships and complementary cues. It has achieved promising performance in a wide range of applications, including medical analysis, affective computing, multimedia understanding, and autonomous perception~\cite{baltruvsaitis2019multimodal_1,xu2023multimodal_2}. Most existing multimodal methods assume that all modalities are available for every sample. In real-world settings, however, modality missingness is common because of constraints on data acquisition and deployment~\cite{wu2026deep_13,ma2021smil_5}. This missingness makes robust and reliable prediction under arbitrary missing patterns a fundamental challenge~\cite{reza2025robust_14,ma2022multimodal_15}.

Existing approaches to incomplete multimodal learning can be broadly categorized into imputation-based and imputation-free methods~\cite{wu2026deep_13}. Imputation-based methods recover missing inputs or representations from the observed modalities~\cite{khattar2019mvae_3,zhang2022m3care_4}. Nevertheless, these methods assume that the missing modality can be fully and reliably inferred from the observed ones. In practice, multimodal data contain both \emph{shared} information across modalities and \emph{specific} information unique to each modality~\cite{hazarika2020misa_17}. While shared information may be aligned and estimated across modalities, specific information is not necessarily recoverable from the observed modalities~\cite{liang2023factorized_18,dai2025unbiased_19}. Consequently, reconstructing the latter may introduce plausible yet sample-inconsistent evidence, leading to unreliable predictions and serious risks in high-stakes applications such as medical diagnosis~\cite{zhang2022m3care_4,zeng2022mitigating_16}.

In contrast, imputation-free methods seek to mitigate performance degradation through robust representations and architectures, without explicitly reconstructing missing modalities~\cite{wang2023multi_10,li2025simmlm_9,xu2024leveraging_36}. They nevertheless often face a trade-off between representation robustness and information preservation. Overemphasizing representation robustness and consistency across missing patterns may suppress useful complementary specific information, leading to suboptimal performance~\cite{wei2024robust_20}. Conversely, preserving all available information exposes the model to substantial distribution shifts across missing modality combinations, complicating robust learning and generalization~\cite{zhuang2025cmad_21}.

\begin{figure*}[t]
    \centering
    \includegraphics[width=0.96\textwidth]{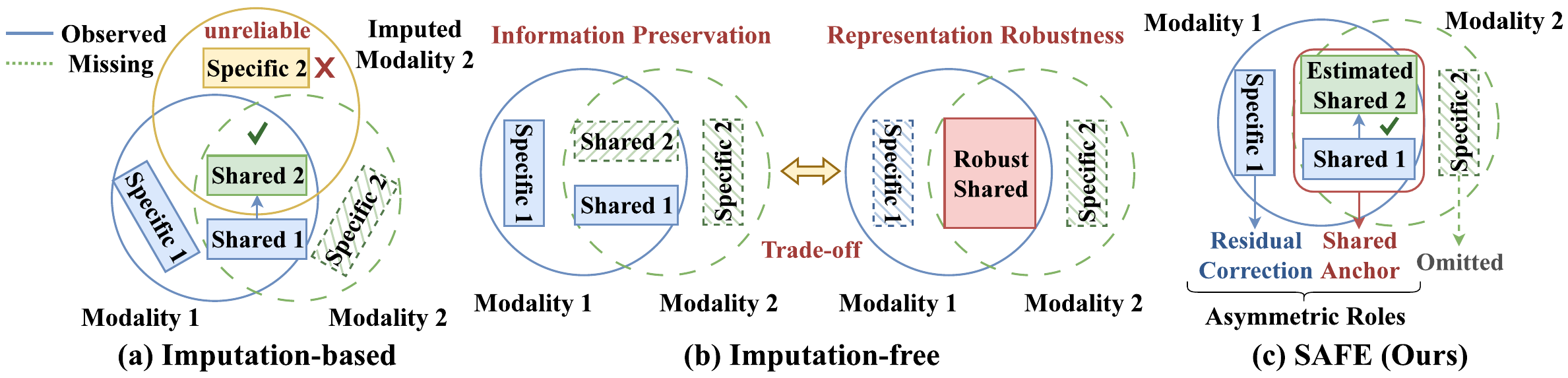}
    \caption{Comparison of incomplete multimodal learning paradigms.}
    \label{fig:motivation}
\end{figure*}

As illustrated in Figure~\ref{fig:motivation}, existing approaches struggle to maintain a stable predictive basis across missing patterns without sacrificing useful complementary evidence from the observed modalities. We address this challenge by assigning asymmetric predictive roles to two types of representations. \emph{Shared} representations capture semantics that are consistent across modalities and can be estimated from the observed ones. \emph{Specific} representations provide complementary cues unique to each modality, but become unavailable when that modality is missing and may contain modality noise or unreliable evidence~\cite{gao2024embracing_37}. Accordingly, shared representations form the primary prediction pathway, while specific representations are used only to correct the shared prediction when available and reliable. To the best of our knowledge, we are the first to explicitly assign such asymmetric roles to \emph{shared} and \emph{specific} representations in incomplete multimodal learning.

We therefore propose \textbf{SAFE}, a \textbf{S}hared-\textbf{A}nchored \textbf{F}ram\textbf{E}work for incomplete multimodal learning. SAFE disentangles each modality into shared and specific representations. It promotes consistency among the observed shared representations through \emph{Shared Center Alignment}, while learning the specific representations through a modality discrimination objective and task supervision. When a modality is missing, SAFE estimates only its transferable shared representation and omits the unavailable specific component. The observed and estimated shared representations are then aggregated to produce a stable \emph{shared prediction anchor}.

To integrate shared and specific representations, SAFE further introduces a \emph{shared-guided reliable fusion} mechanism. Rather than directly combining their representations, the mechanism treats the prediction produced by each observed specific representation as a candidate residual correction and evaluates its reliability relative to the shared prediction anchor. It explicitly suppresses corrections associated with missing modalities and employs a \emph{correction reliability constraint} to favor beneficial corrections over unreliable ones. This design preserves complementary modality-specific evidence without compromising the stability of the shared prediction pathway.

Our main contributions are summarized as follows:

\begin{itemize}
\item We propose SAFE, a shared-anchored and role-asymmetric framework that disentangles shared and specific representations, estimates transferable shared representations for missing modalities, and treats specific predictions as residual corrections.

\item SAFE introduces shared-guided reliable fusion with a correction reliability constraint to regulate modality-specific residuals and suppress harmful corrections.

\item SAFE is task-agnostic and applicable to different tasks and datasets. Extensive experiments demonstrate that it consistently outperforms state-of-the-art methods under both complete and incomplete settings.
\end{itemize}

\section{Related Work}

\paragraph{Incomplete Multimodal Learning.}
Incomplete multimodal learning aims to maintain robust prediction when only a subset of modalities is available. Existing approaches can be broadly categorized into imputation-based and imputation-free methods~\cite{wu2026deep_13}. Imputation-based methods reconstruct missing raw inputs or latent representations, or retrieve surrogate information from similar samples. For instance, MVAE~\cite{khattar2019mvae_3} models cross-modal dependencies within a generative latent space, SMIL~\cite{ma2021smil_5} employs Bayesian meta-learning to estimate missing-modality features, and M3Care~\cite{zhang2022m3care_4} retrieves information from similar samples to compensate for unavailable modalities. However, modality-specific information cannot always be reliably inferred from the observed modalities, making the recovered content potentially inaccurate or inconsistent with the target sample. Imputation-free methods instead improve robustness through missingness-aware training, representation learning, or adaptive architectures. ModDrop~\cite{neverova2015moddrop_6} simulates incomplete observations by randomly dropping modalities during training, PASSION~\cite{shi2024passion_7} and DisPro~\cite{xu2025distilled_8} transfer knowledge from complete-modality models through adaptive distillation, and SimMLM~\cite{li2025simmlm_9} dynamically adjusts the contributions of available modality experts under different missing patterns. Despite avoiding explicit reconstruction errors, these methods still face a trade-off between robustness across modality subsets and the preservation of complementary modality-specific information.

\begin{figure*}[t]
    \centering
    \includegraphics[width=0.95\textwidth]{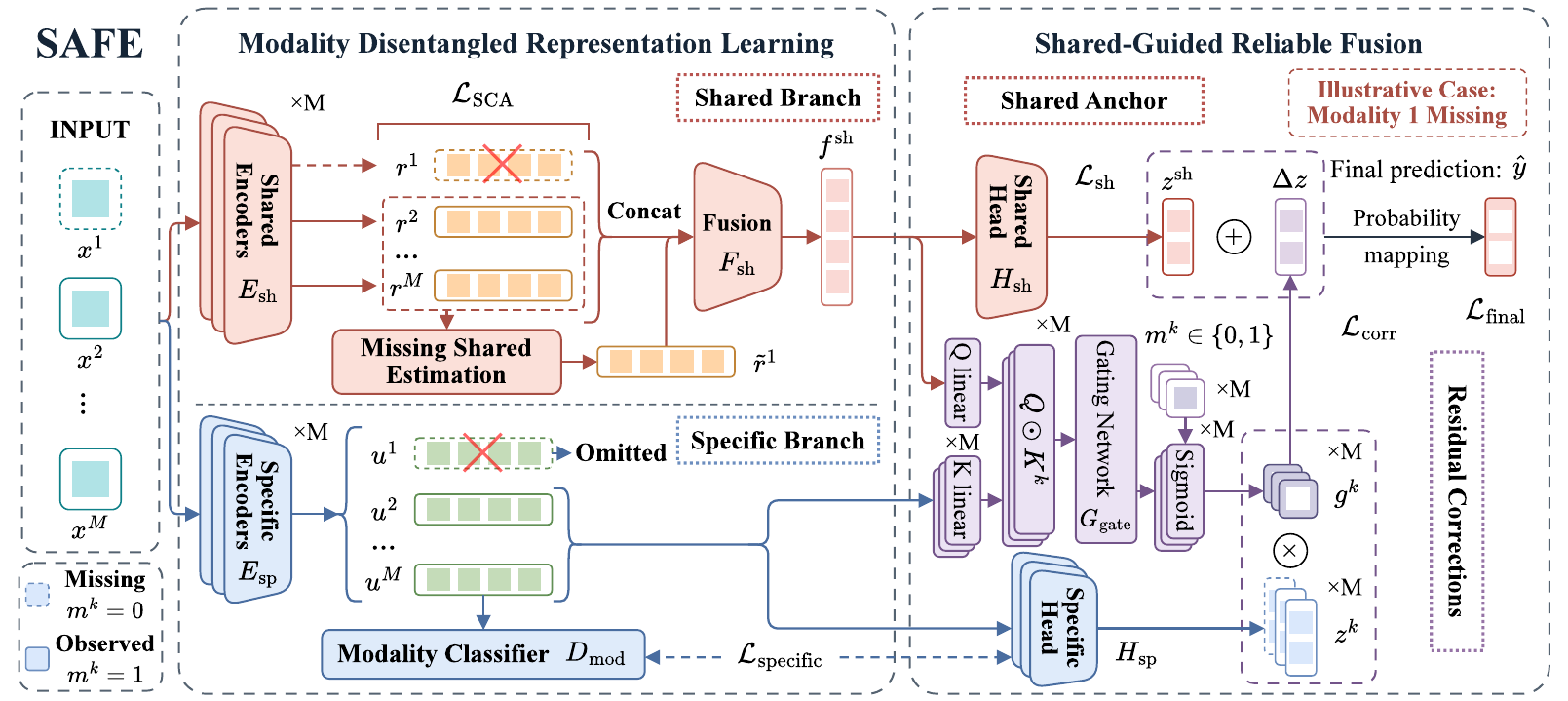}
    \caption{Framework overview of \method{} under incomplete modalities, illustrated with Modality 1 missing. The missing shared representation is estimated and aggregated into $\mathbf{f}^{\mathrm{sh}}$ to produce the prediction anchor $\mathbf{z}^{\mathrm{sh}}$, while available modality-specific predictions $\mathbf{z}^k$ are selectively incorporated as residual corrections with reliability scores $g^k$.}
    \label{fig:method_overview}
\end{figure*}

\paragraph{Disentangled Multimodal Representation Learning.}
Disentangled multimodal representation learning decomposes multimodal features into shared representations that capture cross-modal semantic consistency and specific representations that preserve complementary cues unique to each modality~\cite{lee2021private_22,yang2022disentangled_23}. Such decomposition helps alleviate semantic conflicts caused by directly aligning or fusing heterogeneous modality features~\cite{hazarika2020misa_17}. Existing methods typically align shared representations through consistency regularization or distribution alignment objectives, while encouraging specific representations to retain information unique to each modality through modality discrimination or independence constraints~\cite{yang2023confede_25,yang2022learning_24}. For example, ShaSpec~\cite{wang2023multi_10} promotes consistency among shared representations and preserves information unique to each modality through distribution alignment and domain classification. DrFuse~\cite{yao2024drfuse_11} and DRIM~\cite{robinet2024drim_12} similarly separate shared and specific representations to reduce cross-modal interference and improve robustness under heterogeneous or incomplete inputs. Although these methods disentangle shared and specific representations, they typically do not explicitly distinguish their predictive roles in subsequent fusion and downstream prediction~\cite{hazarika2020misa_17,wang2023multi_10}.

\section{Methodology}
\label{sec:method}

\subsection{Problem Definition}
\label{sec:problem_definition}

Let
$
\mathcal{D}
=
\left\{
\left(
\mathcal{X}_i,
\mathbf{y}_i,
\mathbf{m}_i
\right)
\right\}_{i=1}^{N}
$
denote a multimodal dataset containing $N$ samples and $M$ modalities, where
$\mathcal{M}=\{1,\ldots,M\}$ denotes the modality set,
$\mathcal{X}_i
=
\left\{
x_i^1,x_i^2,\ldots,x_i^M
\right\}$
is the multimodal input of sample $i$, and $\mathbf{y}_i$ denotes its prediction target. We use a binary observation mask
$\mathbf{m}_i
=
\left[
m_i^1,m_i^2,\ldots,m_i^M
\right]
\in\{0,1\}^{M}$
to indicate modality availability, where $m_i^k=1$ means that modality $k$ is observed and $m_i^k=0$ means that it is missing. The observed modality set is defined as
$\Omega_i
=
\left\{
k\in\mathcal{M}
\mid
m_i^k=1
\right\},$
and we assume that at least one modality is available for every sample. 

The objective is to learn a missingness-aware multimodal predictor
$f_{\theta}:
\left(
\{x_i^k\}_{k\in\Omega_i},
\mathbf{m}_i
\right)
\longrightarrow
\widehat{\mathbf y}_i,$
where $\widehat{\mathbf y}_i$ denotes the final prediction. The predictor can operate under arbitrary non-empty modality subsets without training a separate model for each missing pattern. For simplicity, we omit the sample index $i$ when it is clear from context.

\subsection{Framework Overview}
\label{sec:framework_overview}

As illustrated in Figure~\ref{fig:method_overview}, \method{} consists of modality-disentangled representation learning and shared-guided reliable fusion. For modality $k$, the shared and specific branches extract representations $\mathbf{r}^k$ and $\mathbf{u}^k$, respectively, and assign them asymmetric predictive roles. The shared representations $\mathbf{r}^k$ capture cross-modal consistency and are aggregated into a fused shared representation $\mathbf{f}^{\mathrm{sh}}$ to produce a stable shared prediction anchor $\mathbf{z}^{\mathrm{sh}}$. In contrast, each observed specific representation $\mathbf{u}^k$ preserves complementary information unique to its modality and produces a candidate residual prediction score $\mathbf{z}^k$. These candidate predictions are selectively incorporated into the shared anchor through the shared-guided reliable fusion mechanism. When modality $k$ is missing, only its shared representation is estimated from the observed modalities, while its unavailable specific representation and candidate residual prediction are omitted.

\subsection{Modality Disentangled Representation Learning}
\label{sec:disentangled_representation}

Multimodal observations contain both shared and modality-specific information. To disentangle these two components according to their distinct predictive roles, \method{} employs parallel encoders for each observed modality $k$, producing a shared representation $\mathbf{r}^k=E_{\mathrm{sh}}^k(x^k)$ and a specific representation $\mathbf{u}^k=E_{\mathrm{sp}}^k(x^k)$. $\mathbf{r}^k$ captures cross-modal consistency to establish a stable prediction anchor, whereas $\mathbf{u}^k$ preserves complementary information unique to modality $k$ to refine the shared prediction, thereby establishing a functional separation between the two representations.

\subsubsection{Modality-Shared Representation Learning}
\label{sec:shared_representation}

The shared branch aims to capture information that is consistent across modalities and provides a stable basis for feature aggregation and missing representation estimation. To promote such consistency, shared representations from the same sample should be aligned with a common semantic reference. We therefore propose \emph{Shared Center Alignment} (SCA), which constructs a sample-wise center from the observed shared representations $\mathbf{r}^k$ and aligns each of them with this center.

The shared center $\mathbf{c}$ is computed as the mean of $\{\mathbf{r}^k\}_{k\in\Omega}$:
\begin{equation}
\mathbf{c}
=
\frac{1}{|\Omega|}
\sum_{k\in\Omega}
\mathbf{r}^k.
\label{eq:shared_center}
\end{equation}
The SCA objective is then formulated as
\begin{equation}
\mathcal{L}_{\mathrm{SCA}}
=
\frac{1}{|\Omega|}
\sum_{k\in\Omega}
\left\|
\mathbf{r}^k-\mathbf{c}
\right\|_1,
\label{eq:sca_loss}
\end{equation}
where $\left\|\cdot\right\|_1$ denotes the $\ell_1$ norm. By reducing the discrepancy between $\mathbf{r}^k$ and $\mathbf{c}$, SCA promotes consistent shared information across modalities.

The resulting $\mathbf{c}$ also provides a natural estimate of the
transferable shared representation of a missing modality. Unlike imputation-based methods that fully reconstruct the missing modality~\cite{khattar2019mvae_3,zhang2022m3care_4},
\method{} estimates only its shared representation:
\begin{equation}
\tilde{\mathbf{r}}^k
=
\begin{cases}
\mathbf{r}^k, & m^k=1,\\
\mathbf{c}, & m^k=0.
\end{cases}
\label{eq:shared_completion}
\end{equation}

$\{\tilde{\mathbf r}^k\}_{k=1}^M$ are then aggregated into
a unified shared representation:
\begin{equation}
\mathbf{f}^{\mathrm{sh}}
=
F_{\mathrm{sh}}
\left(
\operatorname{Concat}
\left(
\tilde{\mathbf{r}}^1,
\ldots,
\tilde{\mathbf{r}}^M
\right)
\right),
\label{eq:shared_aggregation}
\end{equation}
where $\operatorname{Concat}(\cdot)$ denotes feature concatenation and
$F_{\mathrm{sh}}$ is the shared aggregation module. The resulting
$\mathbf{f}^{\mathrm{sh}}$ is subsequently used to construct the shared
prediction anchor $\mathbf{z}^{\mathrm{sh}}$.

\subsubsection{Modality-Specific Representation Learning}
\label{sec:specific_representation}

The specific branch preserves complementary information unique to each observed modality for refining the shared prediction anchor. Without explicit constraints, however, the learned representations $\mathbf{u}^k$ may lose modality identity or retain task-irrelevant information. We therefore impose modality discrimination and task supervision to preserve modality specificity while ensuring predictive relevance.

Inspired by domain discrimination in domain adaptation~\cite{ganin2015unsupervised_28}, where a representation that can be correctly classified according to its source modality must retain information unique to that modality, we introduce a modality discrimination loss $\mathcal{L}_{\mathrm{mod}}$ with a modality classifier $D_{\mathrm{mod}}$ to preserve modality-specific information in $\mathbf{u}^k$. The loss is defined as
\begin{equation}
\mathcal{L}_{\mathrm{mod}}
=
\frac{1}{|\Omega|}
\sum_{k\in\Omega}
\operatorname{CE}
\left(
D_{\mathrm{mod}}(\mathbf{u}^k),
k
\right),
\label{eq:modality_discrimination_loss}
\end{equation}
where $\operatorname{CE}(\cdot,\cdot)$ denotes the cross-entropy loss.

Modality discrimination alone may also preserve task-irrelevant variations, such as acquisition artifacts or modality noise. We therefore introduce an
auxiliary task loss for each specific branch to ensure predictive relevance
by supervising the specific prediction score $\mathbf{z}^k$ produced from $\mathbf{u}^k$ through its prediction head $H_{\mathrm{sp}}^k$:
\begin{equation}
\mathcal{L}_{\mathrm{sp}}
=
\frac{1}{|\Omega|}
\sum_{k\in\Omega}
\ell_{\mathrm{task}}
\left(
\mathbf{z}^k,
\mathbf{y}
\right),
\label{eq:specific_task_loss}
\end{equation}
where $\ell_{\mathrm{task}}(\cdot,\cdot)$ denotes the task-specific loss function. In subsequent fusion, each $\mathbf{z}^k$ also serves as a candidate residual correction to the shared prediction anchor and is selectively incorporated according to its reliability.

The overall modality-specific learning objective is
\begin{equation}
\mathcal{L}_{\mathrm{specific}}
=
\mathcal{L}_{\mathrm{sp}}
+
\mathcal{L}_{\mathrm{mod}}.
\label{eq:specific_representation_loss}
\end{equation}

Taken together, modality disentanglement yields a fused shared representation $\mathbf{f}^{\mathrm{sh}}$ that provides stable cross-modal evidence and observed specific representations $\{\mathbf{u}^k\}_{k\in\Omega}$ that retain complementary but potentially unreliable cues.

\subsection{Shared-Guided Reliable Fusion}
\label{sec:reliable_fusion}

Shared-guided reliable fusion assigns asymmetric roles to the shared and specific branches at the prediction level: the shared prediction score $\mathbf{z}^{\mathrm{sh}}$ serves as the shared prediction anchor, whereas each specific prediction score $\mathbf{z}^k$ acts as a candidate residual correction. Specifically, these scores are obtained as
$\mathbf{z}^{\mathrm{sh}}=H_{\mathrm{sh}}(\mathbf{f}^{\mathrm{sh}})$ and
$\mathbf{z}^k=H_{\mathrm{sp}}^k(\mathbf{u}^k)$, where $H_{\mathrm{sh}}$ and $H_{\mathrm{sp}}^k$ denote the shared and specific prediction heads, respectively. A shared-guided gate with a correction reliability constraint then evaluates the reliability of each $\mathbf{z}^k$ and selectively incorporates it into the final prediction.

\subsubsection{Shared-Guided Gating}
\label{sec:shared_guided_gate}

For each observed modality, the shared-guided gating network assigns a reliability score to its specific prediction, indicating whether it should be used to correct the shared prediction anchor. Since the reliability of specific evidence should be assessed with respect to the stable shared context, the gate evaluates each specific representation $\mathbf{u}^k$ under the guidance of the fused shared representation $\mathbf{f}^{\mathrm{sh}}$.

Specifically, $\mathbf{f}^{\mathrm{sh}}$ and $\mathbf{u}^k$ 
are projected into a query and a key, respectively: $\mathbf{Q}=\mathbf{W}_Q\mathbf{f}^{\mathrm{sh}}+\mathbf{b}_Q$ and $\mathbf{K}^k=\mathbf{W}_K^k\mathbf{u}^k+\mathbf{b}_K^k$. Motivated by the query--key formulation in attention~\cite{vaswani2017attention_38}, we compute their element-wise interaction as $\mathbf{h}^k = \mathbf{Q}\odot\mathbf{K}^k,$ where $\odot$ denotes element-wise multiplication.

The learned reliability score is then computed by a lightweight MLP-based gating
network $G_{\mathrm{gate}}$:
\begin{equation}
g^k
=
m^k
\cdot
\sigma
\left(
G_{\mathrm{gate}}
\left(
\mathbf{h}^k
\right)
\right)
\in[0,1],
\qquad
\label{eq:gate_weight}
\end{equation}
where $m^k$ suppresses the correction from a missing modality. Independent sigmoid gates allow multiple reliable specific predictions to contribute simultaneously.

The reliable residual correction and final prediction score are then given by
\begin{equation}
\Delta\mathbf{z}
=
\sum_{k=1}^{M}
g^k\mathbf{z}^k,
\qquad
\mathbf{z}
=
\mathbf{z}^{\mathrm{sh}}
+
\Delta\mathbf{z}.
\label{eq:final_prediction}
\end{equation}
Here, each $\mathbf{z}^k$ serves as a candidate correction, and their gated aggregation $\Delta\mathbf{z}$ forms the reliable residual correction to the shared prediction anchor. Finally, the model output defined in Section~\ref{sec:problem_definition} is
obtained as
$\widehat{\mathbf{y}}=\rho(\mathbf{z})$,
where $\rho(\cdot)$ denotes the probability mapping for the target task.

\subsubsection{Correction Reliability Constraint}
\label{sec:gating_reliability}

Task supervision alone does not explicitly indicate whether
$\Delta\mathbf{z}$ corrects $\mathbf{z}^{\mathrm{sh}}$ or amplifies its error. We therefore constrain both the direction of $\Delta\mathbf{z}$ and its
effect on prediction quality through a \emph{direction consistency constraint} and a \emph{shared prediction lower-bound constraint}.

\noindent\textbf{Direction consistency constraint.}
A reliable $\Delta\mathbf{z}$ should reduce the error of the shared
prediction rather than amplify it. To enforce this property, we introduce a direction consistency loss that penalizes corrections in the same direction as the shared prediction error. We use the
detached shared prediction error as the reference direction:
$\mathbf{p}^{\mathrm{sh}}
=\operatorname{sg}[\rho(\mathbf{z}^{\mathrm{sh}})]$ and
$\mathbf{d}=\mathbf{p}^{\mathrm{sh}}-\mathbf{y}$, where $\operatorname{sg}[\cdot]$ denotes stop-gradient. The direction loss is then defined as
\begin{equation}
\mathcal{L}_{\mathrm{dir}}
=
\operatorname{ReLU}
\left(
\left\langle
\mathbf{d},
\Delta\mathbf{z}
\right\rangle
\right).
\label{eq:direction_loss}
\end{equation}
A correction aligned with $\mathbf{d}$ is penalized, whereas a corrective
one is not.

\noindent\textbf{Shared prediction lower-bound constraint.}
Direction consistency controls the direction of $\Delta\mathbf{z}$ but not
its magnitude; an excessive correction may cause the final prediction $\mathbf{z}$ to perform worse than the shared prediction anchor $\mathbf{z}^{\mathrm{sh}}$. Since prediction quality is measured by the task loss, a correction of appropriate magnitude should not cause $\mathbf{z}$ to incur a higher task loss than $\mathbf{z}^{\mathrm{sh}}$. We therefore define the lower-bound constraint as
\begin{equation}
\mathcal{L}_{\mathrm{lower}}
=
\operatorname{ReLU}
\left(
\ell_{\mathrm{task}}(\mathbf{z},\mathbf{y})
-
\operatorname{sg}
\left[
\ell_{\mathrm{task}}
(\mathbf{z}^{\mathrm{sh}},\mathbf{y})
\right]
\right).
\label{eq:lower_bound_loss}
\end{equation}
It is activated only when residual fusion degrades the shared prediction, while
detaching the shared loss prevents trivial satisfaction by weakening the shared branch.

The complete reliability objective is
\begin{equation}
\mathcal{L}_{\mathrm{corr}}
=
\mathcal{L}_{\mathrm{dir}}
+
\mathcal{L}_{\mathrm{lower}}.
\label{eq:gate_reliability_loss}
\end{equation}
Together, the two constraints encourage beneficial residual corrections while
preserving the stability of the shared prediction anchor.

\subsection{Training Objective}
\label{sec:training_objective}

Beyond the objectives and constraints above, we apply task supervision to the
shared prediction anchor and the final prediction score:
\begin{equation}
\mathcal{L}_{\mathrm{final}}
=
\ell_{\mathrm{task}}(\mathbf{z},\mathbf{y}),
\quad
\mathcal{L}_{\mathrm{sh}}
=
\ell_{\mathrm{task}}(\mathbf{z}^{\mathrm{sh}},\mathbf{y}).
\label{eq:final_shared_task_losses}
\end{equation}
The overall training objective is defined as
\begin{equation}
\mathcal{L}
=
\mathcal{L}_{\mathrm{final}}
+
\mathcal{L}_{\mathrm{sh}}
+
\mathcal{L}_{\mathrm{corr}}
+
\alpha\mathcal{L}_{\mathrm{SCA}}
+
\beta\mathcal{L}_{\mathrm{specific}},
\label{eq:total_objective}
\end{equation}
where $\alpha$ and $\beta$ balance shared representation alignment and modality-specific representation learning. The task losses are instantiated according to the downstream task. During optimization, the overall objective is averaged over the samples in each mini-batch, while modality-dependent objectives are computed only over observed modalities.

\section{Experiments}

\subsection{Datasets}

We evaluate SAFE on three benchmarks covering two tasks: BraTS2020 for multimodal segmentation; CMU-MOSI and avMNIST for multimodal classification.

\paragraph{BraTS2020.}
BraTS2020~\cite{menze2014multimodal_29} contains 369 subjects with T1, T1ce, T2, and FLAIR MRI modalities. Following PASSION~\cite{shi2024passion_7}, we adopt the same preprocessing and train/validation/test split of 219:50:100. The annotations are converted into whole tumor (WT), tumor core (TC), and enhancing tumor (ET), with Dice scores reported for all regions.

\paragraph{CMU-MOSI.}
CMU-MOSI~\cite{zadeh2016mosi_31} contains 2,199 video clips labeled with sentiment scores from $-3$ to $+3$. We use the preprocessed data and fixed train/validation/test split of 1,284:229:686 from MultiBench~\cite{liang2021multibench_32}. Scores below and above zero are classified as negative and positive, respectively, and evaluated using accuracy.

\paragraph{avMNIST.}
avMNIST~\cite{vielzeuf2018centralnet_30} contains 1,500 paired audio-visual samples from ten digit classes. Following previous work~\cite{ma2021smil_5,li2025simmlm_9}, the image and audio inputs are represented as a $28\times28$ grayscale image and a $20\times20$ MFCC spectrogram, respectively. We use a train/validation/test split of 1,050:150:300 and report accuracy for each modality setting and their average.

\subsection{Implementation Details}
SAFE is trained in two stages. We first pretrain a unimodal network for each modality and use its encoder to initialize the shared and specific encoders. In both stages, modalities are randomly dropped to simulate missing-modality scenarios.

For BraTS2020, we use 3D nnU-Net~\cite{isensee2021nnunet_33} with $128^3$ input patches and fuse shared features at the bottleneck and skip levels. The two stages are trained for 150 and 300 epochs with batch size 2 and learning rate $10^{-4}$, using Dice and binary cross-entropy losses. For CMU-MOSI, we use lightweight two-layer Transformer encoders and MLP-based shared fusion, with 40 and 80 epochs, batch size 32, learning rate $10^{-4}$, and MSE loss. For avMNIST, we use LeNet-5~\cite{lecun1998gradient_34} encoders and MLP-based shared fusion, with 40 and 80 training epochs, batch size 128, learning rate $10^{-3}$, and cross-entropy loss. 

All experiments use AdamW with cosine annealing on a single Ascend 910B NPU. We set $\alpha=0.5$ and $\beta=0.2$ across all datasets. Further architectural and optimization details are provided in the supplementary material.

\begin{table*}[t]
    \centering
    \small
    \setlength{\tabcolsep}{2.15pt}
    \renewcommand{\arraystretch}{1.0}

    \begin{tabular}{
        @{}
        c
        !{\vrule width 0.4pt}
        l
        !{\vrule width 0.4pt}
        *{15}{c}
        !{\vrule width 0.4pt}
        c
        @{}
    }
        \toprule

        \multirow{4}{*}{
            \rotatebox[origin=c]{90}{\textbf{Modality}}
        }
        & \textbf{FLAIR}
        & $\circ$ & $\circ$ & $\circ$ & $\bullet$
        & $\circ$ & $\circ$ & $\bullet$ & $\circ$ & $\bullet$
        & $\bullet$ & $\bullet$ & $\bullet$ & $\bullet$ & $\circ$
        & $\bullet$
        & \multirow{4}{*}{\textbf{Avg.}} \\

        & \textbf{T1}
        & $\circ$ & $\circ$ & $\bullet$ & $\circ$
        & $\circ$ & $\bullet$ & $\bullet$ & $\bullet$ & $\circ$
        & $\circ$ & $\bullet$ & $\bullet$ & $\circ$ & $\bullet$
        & $\bullet$
        & \\

        & \textbf{T1ce}
        & $\circ$ & $\bullet$ & $\circ$ & $\circ$
        & $\bullet$ & $\bullet$ & $\circ$ & $\circ$ & $\circ$
        & $\bullet$ & $\bullet$ & $\circ$ & $\bullet$ & $\bullet$
        & $\bullet$
        & \\

        & \textbf{T2}
        & $\bullet$ & $\circ$ & $\circ$ & $\circ$
        & $\bullet$ & $\circ$ & $\circ$ & $\bullet$ & $\bullet$
        & $\circ$ & $\circ$ & $\bullet$ & $\bullet$ & $\bullet$
        & $\bullet$
        & \\

        \midrule

        % ==================== WT ====================
        \multirow{5}{*}{\textbf{WT}}
        & ShaSpec
        & 80.21 & 72.30 & 69.78 & 85.06
        & 83.72 & 75.73 & 87.22 & 83.46 & 87.77
        & 87.23 & 87.90 & 88.38 & 88.67 & 84.62
        & 88.96
        & 83.40 \\

        & PASSION
        & 82.25 & 69.27 & 68.53 & 82.28
        & 83.94 & 74.07 & 85.51 & 84.90 & 86.42
        & 85.18 & 86.61 & 87.63 & 87.36 & 85.40
        & 88.30
        & 82.51 \\

        & UniMRSeg
        & 84.54 & \textbf{80.49} & \textbf{79.72} & 84.45
        & 85.66 & 81.46 & 86.27 & 85.97 & 86.76
        & 86.54 & 88.81 & \underline{89.87} & 89.46
        & \underline{89.04}
        & \underline{90.45}
        & 85.97 \\

        & SimMLM
        & \textbf{86.09} & 78.60 & 76.02 & \underline{87.76}
        & \underline{86.97} & \underline{81.80} & \underline{88.51}
        & \underline{86.75} & \underline{89.47} & \underline{88.60}
        & \underline{89.12} & 89.74 & \underline{89.80} & 87.22
        & 89.95
        & \underline{86.43} \\

        & \textbf{SAFE (Ours)}
        & \underline{85.84} & \underline{80.31} & \underline{77.48}
        & \textbf{88.15}
        & \textbf{88.13} & \textbf{83.04} & \textbf{90.17}
        & \textbf{88.11} & \textbf{89.74} & \textbf{90.78}
        & \textbf{91.32} & \textbf{90.67} & \textbf{90.94}
        & \textbf{89.27}
        & \textbf{91.64}
        & \textbf{87.71} \\

        \midrule

        % ==================== TC ====================
        \multirow{5}{*}{\textbf{TC}}
        & ShaSpec
        & 63.94 & 79.12 & 60.59 & 64.50
        & 82.27 & 81.70 & 70.58 & 67.02 & 68.32
        & 82.37 & \underline{83.24} & 69.72 & 82.53 & 82.82
        & \underline{83.02}
        & 74.78 \\

        & PASSION
        & 66.77 & 77.24 & 59.53 & 64.30
        & 81.90 & 81.45 & 70.28 & 70.39 & 70.70
        & 80.16 & 81.67 & 72.83 & 81.97 & 83.28
        & 82.80
        & 75.02 \\

        & UniMRSeg
        & 68.94 & 78.33 & 63.32 & 66.69
        & 82.43 & 82.06 & 72.00 & \underline{72.09} & 72.34
        & 81.91 & 82.41 & \textbf{80.69} & \underline{83.68}
        & \underline{84.64}
        & 77.12
        & 76.58 \\

        & SimMLM
        & \textbf{71.32} & \underline{81.92} & \underline{67.36}
        & \textbf{69.66}
        & \underline{82.61} & \underline{82.86} & \underline{72.22}
        & 71.58 & \underline{73.58} & \underline{82.63}
        & 83.07 & 74.37 & 82.85 & 82.97
        & 82.92
        & \underline{77.46} \\

        & \textbf{SAFE (Ours)}
        & \underline{69.27} & \textbf{85.20} & \textbf{70.00}
        & \underline{68.43}
        & \textbf{86.07} & \textbf{85.43} & \textbf{75.05}
        & \textbf{75.58} & \textbf{74.25} & \textbf{86.28}
        & \textbf{87.18} & \underline{76.44} & \textbf{86.25}
        & \textbf{86.33}
        & \textbf{86.68}
        & \textbf{79.90} \\

        \midrule

        % ==================== ET ====================
        \multirow{5}{*}{\textbf{ET}}
        & ShaSpec
        & 37.79 & 65.74 & 33.93 & 38.68
        & 68.16 & 67.70 & 40.66 & 39.94 & 41.79
        & 69.10 & 69.74 & 41.93 & 69.24 & 68.55
        & 69.63
        & 54.84 \\

        & PASSION
        & 40.08 & 65.81 & 31.99 & 36.67
        & 69.18 & 68.56 & 41.19 & 43.61 & 43.62
        & 68.38 & 69.47 & 45.21 & 68.76 & 71.04
        & 69.64
        & 55.55 \\

        & UniMRSeg
        & \textbf{47.41} & 68.79 & 40.12 & 41.17
        & \underline{71.48} & \underline{71.38} & \textbf{48.45}
        & \textbf{54.44} & \textbf{56.44} & \underline{71.83}
        & \underline{74.93} & \textbf{53.49} & \underline{74.37}
        & \underline{74.56}
        & \underline{75.96}
        & \underline{61.65} \\

        & SimMLM
        & 45.62 & \underline{70.46} & \underline{40.47}
        & \textbf{42.86}
        & 71.34 & 70.52 & 42.80 & 44.48 & 46.92
        & 70.60 & 71.34 & 45.42 & 71.35 & 71.34
        & 71.34
        & 58.46 \\

        & \textbf{SAFE (Ours)}
        & \underline{46.50} & \textbf{78.46} & \textbf{41.30}
        & \underline{41.71}
        & \textbf{78.17} & \textbf{77.30} & \underline{44.91}
        & \underline{48.24} & \underline{50.50} & \textbf{76.80}
        & \textbf{75.49} & \underline{51.92} & \textbf{76.01}
        & \textbf{78.54}
        & \textbf{77.85}
        & \textbf{62.91} \\

        \bottomrule
    \end{tabular}

    \caption{Dice scores (\%) on BraTS2020 under all 15 non-empty modality combinations. The availability of FLAIR, T1, T1ce, and T2 is denoted by $\bullet$ and $\circ$ for available and missing modalities, respectively. The best and second-best results under each modality combination are shown in bold and underlined, respectively.}
    \label{tab:brats_20}
\end{table*}

\subsection{Segmentation Results}

We compare SAFE with four current state-of-the-art (SOTA) methods, including ShaSpec~\cite{wang2023multi_10}, PASSION~\cite{shi2024passion_7}, UniMRSeg~\cite{zhao2025unimrseg_35}, and SimMLM~\cite{li2025simmlm_9}. Table~\ref{tab:brats_20} reports Dice scores for WT, TC, and ET under all 15 non-empty combinations of the four MRI modalities.

SAFE achieves the strongest average performance across all three tumor regions, with Dice scores of 87.71\%, 79.90\%, and 62.91\% for WT, TC, and ET, outperforming the best baseline by 1.28, 2.44, and 1.26 percentage points, respectively. Notably, although PASSION and UniMRSeg are specifically designed for incomplete multimodal segmentation, the task-agnostic SAFE consistently outperforms both methods across all three regions.

Across all 45 comparisons, SAFE ranks first or second in every case, including 33 first-place results. Its gains are particularly pronounced in representative incomplete settings. For example, under the T1ce+T2 setting, it surpasses the strongest baseline by 1.16, 3.46, and 6.69 points on WT, TC, and ET, respectively. With all modalities, SAFE remains best across all three regions, including a 3.66-point gain on TC.
 
These consistent improvements across complete and incomplete settings validate SAFE's role-asymmetric design: the shared anchor stabilizes prediction, while reliable residual corrections preserve useful modality-specific evidence.

\begin{table}[t]
    \centering
    \small
    \setlength{\tabcolsep}{2.4pt}
    \renewcommand{\arraystretch}{1.0}

    % Explicitly reserve sufficient width for the dataset column.
    \newcommand{\datasetbox}[1]{%
        \makebox[4.8em][c]{#1}%
    }

    \begin{tabular*}{\columnwidth}{@{\extracolsep{\fill}}c|c|cccc@{}}
        \toprule
        \datasetbox{\textbf{Dataset}}
        & \textbf{Modality}
        & \textbf{ShaSpec}
        & \textbf{DMRNet}
        & \textbf{SimMLM}
        & \textbf{SAFE} \\
        \midrule

        \multirow{8}{*}{
            \datasetbox{
                \makecell[c]{\textbf{CMU-}\\\textbf{MOSI}}
            }
        }
        & $\{t\}$
        & 73.59
        & 74.57
        & \underline{74.77}
        & \textbf{75.55} \\

        & $\{a\}$
        & 51.83
        & 51.49
        & \underline{53.66}
        & \textbf{53.86} \\

        & $\{v\}$
        & 52.40
        & \underline{53.90}
        & 51.34
        & \textbf{54.93} \\

        & $\{t,a\}$
        & 73.93
        & 74.78
        & \underline{75.46}
        & \textbf{77.01} \\

        & $\{t,v\}$
        & 73.67
        & 74.25
        & \underline{74.85}
        & \textbf{76.52} \\

        & $\{a,v\}$
        & 52.44
        & \underline{53.70}
        & 53.50
        & \textbf{55.05} \\

        & $\{t,a,v\}$
        & 74.12
        & 75.76
        & \underline{76.10}
        & \textbf{78.07} \\

        \cmidrule(l{0pt}r{0pt}){2-6}
        & \textbf{Avg.}
        & 64.57
        & 65.49
        & \underline{65.67}
        & \textbf{67.28}$^{\dagger}$ \\

        \midrule

        \multirow{4}{*}{
            \datasetbox{\textbf{avMNIST}}
        }
        & $\{a\}$
        & 90.04
        & 91.08
        & \underline{92.75}
        & \textbf{93.75} \\

        & $\{v\}$
        & 93.25
        & 92.38
        & \underline{93.42}
        & \textbf{94.58} \\

        & $\{a,v\}$
        & 98.50
        & \underline{98.79}
        & 98.75
        & \textbf{99.13} \\

        \cmidrule(l{0pt}r{0pt}){2-6}
        & \textbf{Avg.}
        & 93.93
        & 94.08
        & \underline{94.97}
        & \textbf{95.82}$^{\dagger}$ \\

        \bottomrule
    \end{tabular*}

    \caption{Classification accuracy (\%) averaged over eight random seeds on CMU-MOSI and avMNIST under different modality subsets. The best and second-best results are shown in bold and underlined, respectively. $\dagger$ indicates a significant improvement over SimMLM in average accuracy at $p<0.05$ under a two-sided paired sign-flip permutation test (CMU-MOSI: $p=0.0078$; avMNIST: $p=0.016$).}
    \label{tab:classification_results}
\end{table}

\subsection{Classification Results}

Table~\ref{tab:classification_results} compares SAFE with three task-agnostic incomplete multimodal learning methods, ShaSpec~\cite{wang2023multi_10}, DMRNet~\cite{wei2024robust_20}, and SimMLM~\cite{li2025simmlm_9}, under all non-empty modality subsets. All results are averaged over eight random seeds. Here, $t$, $a$, and $v$ denote the text, audio, and visual modalities, respectively.

Across both classification benchmarks, SAFE achieves the highest accuracy under every modality setting, averaging 67.28\% on CMU-MOSI and 95.82\% on avMNIST, 1.61 and 0.85 points above SimMLM, respectively. On CMU-MOSI, it remains strongest even without the dominant text modality, demonstrating robustness to severe information loss. The average improvements over SimMLM are statistically significant on both datasets under a two-sided paired sign-flip permutation test ($p=0.0078$ and $p=0.016$).

\begin{figure}[t]
    \centering
    \includegraphics[width=0.97\columnwidth]{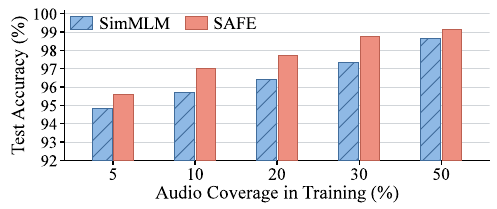}
    \caption{Test accuracy on avMNIST under different audio coverage ratios during training. Both models are tested with complete audio-visual inputs.}
    \label{fig:audio_coverage}
\end{figure}

To further evaluate robustness to training-time missingness, we vary the proportion of training samples with available audio from 5\% to 50\% on avMNIST and test with complete audio-visual inputs. As shown in Figure~\ref{fig:audio_coverage}, SAFE consistently outperforms SimMLM across all coverage levels, demonstrating its robustness to different levels of training-time modality missingness and effective use of limited multimodal observations.

Overall, these results validate SAFE's task-agnostic and role-asymmetric design, which maintains stable prediction while exploiting available complementary information across modality subsets and training-time missing rates.

\subsection{Ablation Study and Analysis}

To further evaluate \method{}, we conduct a series of additional experiments on BraTS2020 to analyze its effectiveness and characteristics from multiple perspectives.

\begin{table}[t]
    \centering
    \small
    \setlength{\tabcolsep}{3.6pt}
    \renewcommand{\arraystretch}{1.0}
    \begin{tabular}{@{}c!{\vrule width 0.2pt}ccc!{\vrule width 0.2pt}cccc}
        \toprule
        \textbf{ID}
        & \shortstack{\textbf{Shared}\\\textbf{Branch}}
        & \shortstack{\textbf{Specific}\\\textbf{Branch}}
        & \shortstack{\textbf{Reliable}\\\textbf{Fusion}}
        & \textbf{WT}
        & \textbf{TC}
        & \textbf{ET}
        & \textbf{Avg.} \\
        \midrule
        A &            &            &            & 81.83 & 72.28 & 54.41 & 69.51 \\
        B & \checkmark &            &            & 84.77 & 74.32 & 56.26 & 71.78 \\
        C & \checkmark & \checkmark &            & 86.53 & 77.35 & 58.94 & 74.27 \\
        D & \checkmark & \checkmark & \checkmark
          & \textbf{87.71} & \textbf{79.90} & \textbf{62.91} & \textbf{76.84} \\
        \bottomrule
    \end{tabular}
    \caption{Component ablation on BraTS2020 under all non-empty modality
    subsets. Shared Branch, Specific Branch, and Reliable Fusion correspond
    to modality-shared representation learning, modality-specific
    representation learning, and shared-guided reliable fusion, respectively.}
    \label{tab:ablation}
\end{table}

\paragraph{Component Ablation.}

As shown in Table~\ref{tab:ablation}, Variant A retains only the nnU-Net backbone. Variant B adds the Shared Branch to align, complete, and aggregate shared representations into a prediction anchor. Variant C further introduces the Specific Branch with modality discrimination and task supervision, and directly averages the shared and specific predictions. Variant D builds on C by adding Reliable Fusion, which selectively incorporates specific predictions as residual corrections to form the complete \method{}. The improvement from A to B confirms the benefit of the shared prediction anchor, while the gain from B to C demonstrates the complementary value of modality-specific information. D outperforming C shows that reliable residual fusion is more effective than direct averaging, validating the asymmetric roles of the shared and specific branches.

\begin{figure}[t]
    \centering
    \includegraphics[width=0.97\columnwidth]{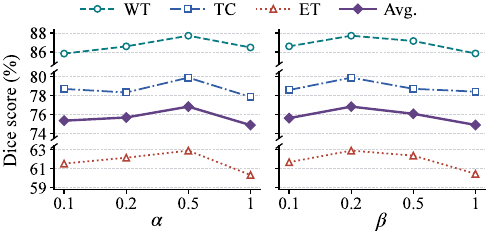}
    \caption{Sensitivity of \method{} to the loss weights $\alpha$ and $\beta$ on BraTS2020.}
    \label{fig:hyperparameter}
\end{figure}

\paragraph{Hyperparameter Sensitivity.}
Figure~\ref{fig:hyperparameter} studies the weights $\alpha$ and $\beta$ for shared representation alignment and modality-specific representation learning, respectively. \method{} remains relatively stable across the tested ranges and achieves the best average Dice at $\alpha=0.5$ and $\beta=0.2$. The performance decline at overly small or large values indicates that moderate regularization better balances shared consistency and modality-specific discrimination.

\begin{figure}[t]
    \centering
    \includegraphics[width=0.97\columnwidth]{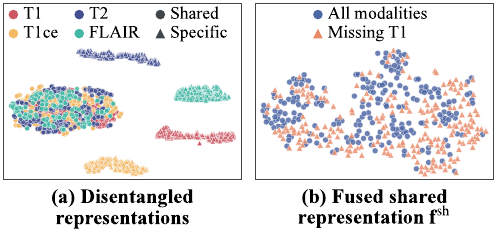}
    \caption{t-SNE visualization on the BraTS2020 training set. (a) Shared and specific representations across modalities. (b) Fused shared representations $\mathbf{f}^{\mathrm{sh}}$ produced with all modalities and with T1 missing.}
    \label{fig:representation_visualization}
\end{figure}

\paragraph{Representation Visualization.}
Figure~\ref{fig:representation_visualization} visualizes the learned representations on the training set using t-SNE. In Figure~\ref{fig:representation_visualization}(a), shared representations from different modalities exhibit substantial overlap, while specific representations form clearly separated modality-dependent clusters, indicating effective shared-specific disentanglement. Figure~\ref{fig:representation_visualization}(b) further shows that the fused shared representations under missing T1 largely preserve the distribution obtained with complete modalities, without an evident distribution shift. This supports the ability of the shared branch to maintain a consistent representation under modality missingness.

Further analyses and discussions, including ablations of reliable fusion, analyses of reliability scores, and computational efficiency, are provided in the supplementary material.

\section{Conclusion}

We proposed SAFE, a task-agnostic framework for incomplete multimodal learning that assigns asymmetric predictive roles to shared and modality-specific information. SAFE constructs a stable prediction anchor from shared representations and selectively incorporates reliable modality-specific predictions as residual corrections, while avoiding the reconstruction of unavailable specific information. Experiments on multimodal classification and segmentation benchmarks demonstrate consistent improvements under both complete and incomplete modality settings, validating the effectiveness and generality of the proposed design.

\section*{Acknowledgments}

This work is partially supported by the Joint Research Project of the Shijiazhuang-Peking University Cooperation Program, NSFC (No. U23A20463), the Beijing Natural Science Foundation (No. L248059), and the Gem Flower Healthcare Research Foundation (No. GTBSHZDXM-20250X/GTBSHMSXM-20250X). We also acknowledge the High-Performance Computing Platform of Peking University for providing computational resources.

\bibliography{references}

@article{baltruvsaitis2019multimodal_1,
  title={Multimodal machine learning: A survey and taxonomy},
  author={Baltru{\v{s}}aitis, Tadas and Ahuja, Chaitanya and Morency, Louis-Philippe},
  journal={IEEE Transactions on Pattern Analysis and Machine Intelligence},
  volume={41},
  number={2},
  pages={423--443},
  year={2019},
  publisher={IEEE}
}

@article{xu2023multimodal_2,
  title={Multimodal learning with transformers: A survey},
  author={Xu, Peng and Zhu, Xiatian and Clifton, David A},
  journal={IEEE Transactions on Pattern Analysis and Machine Intelligence},
  volume={45},
  number={10},
  pages={12113--12132},
  year={2023},
  publisher={IEEE}
}

@inproceedings{khattar2019mvae_3,
  title={{MVAE}: Multimodal variational autoencoder for fake news detection},
  author={Khattar, Dhruv and Goud, Jaipal Singh and Gupta, Manish and Varma, Vasudeva},
  booktitle={The World Wide Web Conference},
  pages={2915--2921},
  year={2019}
}

@inproceedings{zhang2022m3care_4,
  title={{M3Care}: Learning with missing modalities in multimodal healthcare data},
  author={Zhang, Chaohe and Chu, Xu and Ma, Liantao and Zhu, Yinghao and Wang, Yasha and Wang, Jiangtao and Zhao, Junfeng},
  booktitle={Proceedings of the 28th ACM SIGKDD Conference on Knowledge Discovery and Data Mining},
  pages={2418--2428},
  year={2022}
}

@inproceedings{ma2021smil_5,
  title={{SMIL}: Multimodal learning with severely missing modality},
  author={Ma, Mengmeng and Ren, Jian and Zhao, Long and Tulyakov, Sergey and Wu, Cathy and Peng, Xi},
  booktitle={Proceedings of the AAAI Conference on Artificial Intelligence},
  volume={35},
  number={3},
  pages={2302--2310},
  year={2021}
}

@article{neverova2015moddrop_6,
  title={{ModDrop}: Adaptive multi-modal gesture recognition},
  author={Neverova, Natalia and Wolf, Christian and Taylor, Graham and Nebout, Florian},
  journal={IEEE Transactions on Pattern Analysis and Machine Intelligence},
  volume={38},
  number={8},
  pages={1692--1706},
  year={2016},
  publisher={IEEE}
}

@inproceedings{shi2024passion_7,
  title={{PASSION}: Towards effective incomplete multi-modal medical image segmentation with imbalanced missing rates},
  author={Shi, Junjie and Shang, Caozhi and Sun, Zhaobin and Yu, Li and Yang, Xin and Yan, Zengqiang},
  booktitle={Proceedings of the 32nd ACM International Conference on Multimedia},
  pages={456--465},
  year={2024}
}

@inproceedings{xu2025distilled_8,
  title={Distilled prompt learning for incomplete multimodal survival prediction},
  author={Xu, Yingxue and Zhou, Fengtao and Zhao, Chenyu and Wang, Yihui and Yang, Can and Chen, Hao},
  booktitle={Proceedings of the IEEE/CVF Conference on Computer Vision and Pattern Recognition},
  pages={5102--5111},
  year={2025}
}

@inproceedings{li2025simmlm_9,
  title={{SimMLM}: A simple framework for multi-modal learning with missing modality},
  author={Li, Sijie and Chen, Chen and Han, Jungong},
  booktitle={Proceedings of the IEEE/CVF International Conference on Computer Vision},
  pages={24068--24077},
  year={2025}
}

@inproceedings{wang2023multi_10,
  title={Multi-modal learning with missing modality via shared-specific feature modelling},
  author={Wang, Hu and Chen, Yuanhong and Ma, Congbo and Avery, Jodie and Hull, Louise and Carneiro, Gustavo},
  booktitle={Proceedings of the IEEE/CVF Conference on Computer Vision and Pattern Recognition},
  pages={15878--15887},
  year={2023}
}

@inproceedings{yao2024drfuse_11,
  title={{DrFuse}: Learning disentangled representation for clinical multi-modal fusion with missing modality and modal inconsistency},
  author={Yao, Wenfang and Yin, Kejing and Cheung, William K and Liu, Jia and Qin, Jing},
  booktitle={Proceedings of the AAAI Conference on Artificial Intelligence},
  volume={38},
  number={15},
  pages={16416--16424},
  year={2024}
}

@inproceedings{robinet2024drim_12,
  title={{DRIM}: Learning disentangled representations from incomplete multimodal healthcare data},
  author={Robinet, Lucas and Berjaoui, Ahmad and Kheil, Ziad and Cohen-Jonathan Moyal, Elizabeth},
  booktitle={International Conference on Medical Image Computing and Computer-Assisted Intervention},
  pages={163--173},
  year={2024},
  publisher={Springer}
}

@article{wu2026deep_13,
title={Deep multimodal learning with missing modality: A survey},
author={Wu, Renjie and Wang, Hu and Chen, Hsiang-Ting and Carneiro, Gustavo},
journal={Transactions on Machine Learning Research},
issn={2835-8856},
year={2026},
note={Survey Certification}
}

@ARTICLE{reza2025robust_14,
  author={Reza, Md Kaykobad and Prater-Bennette, Ashley and Asif, M. Salman},
  journal={IEEE Transactions on Pattern Analysis and Machine Intelligence}, 
  title={Robust multimodal learning with missing modalities via parameter-efficient adaptation}, 
  year={2025},
  volume={47},
  number={2},
  pages={742--754},
  doi={10.1109/TPAMI.2024.3476487}
}

@inproceedings{ma2022multimodal_15,
  title={Are multimodal transformers robust to missing modality?},
  author={Ma, Mengmeng and Ren, Jian and Zhao, Long and Testuggine, Davide and Peng, Xi},
  booktitle={Proceedings of the IEEE/CVF Conference on Computer Vision and Pattern Recognition},
  pages={18177--18186},
  year={2022}
}

@inproceedings{zeng2022mitigating_16,
  title={Mitigating inconsistencies in multimodal sentiment analysis under uncertain missing modalities},
  author={Zeng, Jiandian and Zhou, Jiantao and Liu, Tianyi},
  booktitle={Proceedings of the 2022 Conference on Empirical Methods in Natural Language Processing},
  pages={2924--2934},
  year={2022}
}

@inproceedings{hazarika2020misa_17,
  title={{MISA}: Modality-invariant and -specific representations for multimodal sentiment analysis},
  author={Hazarika, Devamanyu and Zimmermann, Roger and Poria, Soujanya},
  booktitle={Proceedings of the 28th ACM International Conference on Multimedia},
  pages={1122--1131},
  year={2020}
}

@inproceedings{liang2023factorized_18,
  title={Factorized contrastive learning: Going beyond multi-view redundancy},
  author={Liang, Paul Pu and Deng, Zihao and Ma, Martin Q and Zou, James Y and Morency, Louis-Philippe and Salakhutdinov, Ruslan},
  booktitle={Advances in Neural Information Processing Systems},
  volume={36},
  pages={32971--32998},
  year={2023}
}

@inproceedings{dai2025unbiased_19,
  title={Unbiased missing-modality multimodal learning},
  author={Dai, Ruiting and Li, Chenxi and Yan, Yandong and Mo, Lisi and Qin, Ke and He, Tao},
  booktitle={Proceedings of the IEEE/CVF International Conference on Computer Vision},
  pages={24507--24517},
  year={2025}
}

@inproceedings{wei2024robust_20,
  title={Robust multimodal learning via representation decoupling},
  author={Wei, Shicai and Luo, Yang and Wang, Yuji and Luo, Chunbo},
  booktitle={European Conference on Computer Vision},
  pages={38--54},
  year={2024},
  organization={Springer}
}

@inproceedings{zhuang2025cmad_21,
  title={{CMAD}: Correlation-aware and modalities-aware distillation for multimodal sentiment analysis with missing modalities},
  author={Zhuang, Yan and Liu, Minhao and Bai, Wei and Zhang, Yanru and Zhang, Xiaoyue and Deng, Jiawen and Ren, Fuji},
  booktitle={Proceedings of the IEEE/CVF International Conference on Computer Vision},
  pages={4626--4636},
  year={2025}
}

@inproceedings{lee2021private_22,
  title={Private-shared disentangled multimodal {VAE} for learning of latent representations},
  author={Lee, Mihee and Pavlovic, Vladimir},
  booktitle={Proceedings of the IEEE/CVF Conference on Computer Vision and Pattern Recognition Workshops},
  pages={1692--1700},
  year={2021}
}

@inproceedings{yang2022disentangled_23,
  title={Disentangled representation learning for multimodal emotion recognition},
  author={Yang, Dingkang and Huang, Shuai and Kuang, Haopeng and Du, Yangtao and Zhang, Lihua},
  booktitle={Proceedings of the 30th ACM International Conference on Multimedia},
  pages={1642--1651},
  year={2022}
}

@inproceedings{yang2022learning_24,
  title={Learning modality-specific and -agnostic representations for asynchronous multimodal language sequences},
  author={Yang, Dingkang and Kuang, Haopeng and Huang, Shuai and Zhang, Lihua},
  booktitle={Proceedings of the 30th ACM International Conference on Multimedia},
  pages={1708--1717},
  year={2022}
}

@inproceedings{yang2023confede_25,
  title={{ConFEDE}: Contrastive feature decomposition for multimodal sentiment analysis},
  author={Yang, Jiuding and Yu, Yakun and Niu, Di and Guo, Weidong and Xu, Yu},
  booktitle={Proceedings of the 61st Annual Meeting of the Association for Computational Linguistics},
  pages={7617--7630},
  year={2023}
}

@inproceedings{ganin2015unsupervised_28,
  title={Unsupervised domain adaptation by backpropagation},
  author={Ganin, Yaroslav and Lempitsky, Victor},
  booktitle={Proceedings of the 32nd International Conference on Machine Learning},
  volume={37},
  pages={1180--1189},
  year={2015},
  publisher={PMLR}
}

@article{menze2014multimodal_29,
  title={The multimodal brain tumor image segmentation benchmark ({BRATS})},
  author={Menze, Bjoern H and Jakab, Andras and Bauer, Stefan and Kalpathy-Cramer, Jayashree and Farahani, Keyvan and Kirby, Justin and Burren, Yuliya and Porz, Nicole and Slotboom, Johannes and Wiest, Roland and others},
  journal={IEEE Transactions on Medical Imaging},
  volume={34},
  number={10},
  pages={1993--2024},
  year={2015},
  publisher={IEEE}
}

@inproceedings{vielzeuf2018centralnet_30,
  title={{CentralNet}: A multilayer approach for multimodal fusion},
  author={Vielzeuf, Valentin and Lechervy, Alexis and Pateux, St{\'e}phane and Jurie, Fr{\'e}d{\'e}ric},
  booktitle={Proceedings of the European Conference on Computer Vision Workshops},
  pages={575--589},
  year={2018}
}

@article{zadeh2016mosi_31,
  title={Multimodal sentiment intensity analysis in videos: Facial gestures and verbal messages},
  author={Zadeh, Amir and Zellers, Rowan and Pincus, Eli and Morency, Louis-Philippe},
  journal={IEEE Intelligent Systems},
  volume={31},
  number={6},
  pages={82--88},
  year={2016},
  publisher={IEEE},
  doi={10.1109/MIS.2016.94}
}

@inproceedings{liang2021multibench_32,
  title={{MultiBench}: Multiscale benchmarks for multimodal representation learning},
  author={Liang, Paul Pu and Lyu, Yiwei and Fan, Xiang and Wu, Zetian and Cheng, Yun and Wu, Jason and Chen, Leslie Yufan and Wu, Peter and Lee, Michelle A and Zhu, Yuke and others},
  booktitle={Thirty-fifth Conference on Neural Information Processing Systems Datasets and Benchmarks Track},
  year={2021}
}

@article{isensee2021nnunet_33,
  title={{nnU-Net}: A self-configuring method for deep learning-based biomedical image segmentation},
  author={Isensee, Fabian and Jaeger, Paul F. and Kohl, Simon A. A. and Petersen, Jens and Maier-Hein, Klaus H.},
  journal={Nature Methods},
  volume={18},
  number={2},
  pages={203--211},
  year={2021}
}

@article{lecun1998gradient_34,
  title={Gradient-based learning applied to document recognition},
  author={LeCun, Yann and Bottou, L{\'e}on and Bengio, Yoshua and Haffner, Patrick},
  journal={Proceedings of the IEEE},
  volume={86},
  number={11},
  pages={2278--2324},
  year={1998},
  publisher={IEEE}
}

@inproceedings{zhao2025unimrseg_35,
  title={{UniMRSeg}: Unified modality-relax segmentation via hierarchical self-supervised compensation},
  author={Zhao, Xiaoqi and Pang, Youwei and Yu, Chenyang and Zhang, Lihe and Lu, Huchuan and Lu, Shijian and Fakhri, Georges El and Liu, Xiaofeng},
  booktitle={Advances in Neural Information Processing Systems},
  volume={38},
  year={2025}
}

@inproceedings{xu2024leveraging_36,
  title={Leveraging knowledge of modality experts for incomplete multimodal learning},
  author={Xu, Wenxin and Jiang, Hexin and Liang, Xuefeng},
  booktitle={Proceedings of the 32nd ACM International Conference on Multimedia},
  pages={438--446},
  year={2024}
}

@inproceedings{gao2024embracing_37,
  title={Embracing unimodal aleatoric uncertainty for robust multimodal fusion},
  author={Gao, Zixian and Jiang, Xun and Xu, Xing and Shen, Fumin and Li, Yujie and Shen, Heng Tao},
  booktitle={Proceedings of the IEEE/CVF Conference on Computer Vision and Pattern Recognition},
  pages={26876--26885},
  year={2024}
}

@inproceedings{vaswani2017attention_38,
  title={Attention is all you need},
  author={Vaswani, Ashish and Shazeer, Noam and Parmar, Niki and Uszkoreit, Jakob and Jones, Llion and Gomez, Aidan N and Kaiser, {\L}ukasz and Polosukhin, Illia},
  booktitle={Advances in Neural Information Processing Systems},
  volume={30},
  pages={5998--6008},
  year={2017}
}

\twocolumn[
    \section*{Supplementary Material}
    \vspace{0.5\baselineskip}
]
\setcounter{table}{0}
\setcounter{figure}{0}
\renewcommand{\thetable}{S\arabic{table}}
\renewcommand{\thefigure}{S\arabic{figure}}

\appendix

\section{Detailed Experimental Settings}
\label{sec}

\subsection{Training Protocol}

SAFE is trained using a two-stage procedure. In Stage 1, an independent unimodal model is pretrained for each modality using the corresponding task supervision. Its encoder parameters are then used to initialize both the shared and specific encoders of the same modality. In Stage 2, all components of SAFE are jointly optimized using the objective defined in the main paper.

To simulate incomplete inputs, a non-empty subset of modalities is randomly sampled for each training sample in both stages. The proportions of complete-modality samples are set to 25\%, 50\%, and $1/3$ for BraTS2020, CMU-MOSI, and avMNIST, respectively, while the remaining samples are uniformly distributed across all incomplete non-empty modality subsets. Unobserved inputs are set to zero and indicated by the observation mask. Losses associated with modality-specific representations and predictions are computed only for observed modalities. During evaluation, all non-empty modality combinations are tested using a single trained model.

All experiments  are conducted on a single Ascend 910B NPU. We employ AdamW with cosine annealing and set $\alpha=0.5$ and $\beta=0.2$ across all datasets. The main segmentation and ablation results on BraTS2020 are averaged over three random seeds, while the classification results on CMU-MOSI and avMNIST are averaged over eight random seeds. The shared-guided gate projects the fused shared and observed specific representations into a query and modality-specific keys, whose element-wise interactions are mapped by a lightweight MLP and sigmoid to reliability scores.

For a fair comparison, all baselines follow the same experimental settings as SAFE, including data preprocessing, data splits, modality masking protocols and backbones, while retaining their original architectural designs and learning objectives. ShaSpec and SimMLM adopt the same two-stage training schedule and epoch counts as SAFE, while the remaining baselines follow their original training strategies.

\subsection{BraTS2020}

We follow PASSION~\cite{shi2024passion_7} for preprocessing and data partition. Training samples are randomly cropped into $128\times128\times128$ patches and augmented using random flipping and intensity perturbations.

Both shared and specific encoders follow the 3D nnU-Net architecture~\cite{isensee2021nnunet_33}. For each modality, the shared encoder extracts multi-scale skip features and a bottleneck representation. When a modality is missing, its shared features are estimated from the observed shared features at the corresponding scales. The observed and estimated shared features are then fused at every skip level and at the bottleneck, and processed by a common decoder to produce the shared prediction anchor. Each observed specific encoder is paired with an independent decoder to produce a candidate residual prediction score. The reliability gate selectively incorporates these candidate residual corrections into the shared prediction anchor.

Stage 1 and Stage 2 are trained for 150 and 300 epochs, respectively, with batch size 2 and learning rate $10^{-4}$. The segmentation task loss is the sum of Dice and binary cross-entropy losses. The model is evaluated under all 15 non-empty combinations of the four MRI modalities. For each combination, Dice scores are computed for whole tumor, tumor core, and enhancing tumor.

\subsection{CMU-MOSI}

We use the preprocessed textual, acoustic, and visual sequences provided by MultiBench~\cite{liang2021multibench_32}. Each modality is normalized using statistics computed from the training set and projected into a common latent dimension. The shared and specific encoders are implemented as lightweight Transformers with two layers and two attention heads. Sequence representations are obtained by masked mean pooling, and the completed shared representations are concatenated and fused through an MLP. The two stages are trained for 40 and 80 epochs, respectively, with batch size 32 and learning rate $10^{-4}$. MSE is applied to the continuous sentiment scores during optimization, while scores below and above zero are assigned to the negative and positive classes at evaluation. To control computational cost and focus the evaluation on incomplete multimodal learning, we do not introduce task-specific temporal or sentiment modeling modules. All task-agnostic methods therefore use the same lightweight backbone and training protocol for a fair comparison.

\subsection{avMNIST}

The image and audio modalities are processed using separate LeNet-5 encoders~\cite{lecun1998gradient_34}. The shared and specific encoders have identical architectures but do not share parameters. The completed shared representations are concatenated and fused using an MLP, while each observed specific representation is mapped to an independent candidate residual prediction. The two training stages contain 40 and 80 epochs, respectively, with batch size 128, learning rate $10^{-3}$, hidden dimension 128, and dropout 0.3. Cross-entropy is used for all digit-classification losses. 

\subsection{Task-specific formulation.}

SAFE operates in the prediction score space of the target task. Table~\ref{tab:task_specific}  summarizes the task-specific definitions of the shared prediction anchor $\mathbf{z}^{\mathrm{sh}}$, candidate residual prediction $\mathbf{z}^{k}$, aggregated residual correction $\Delta\mathbf{z}$, output mapping $\rho$, and task loss $\ell_{\mathrm{task}}$ across the three datasets.

\begin{table}[t]
    \centering
    \small
    \setlength{\tabcolsep}{4pt}
    \renewcommand{\arraystretch}{1.1}
    \begin{tabular}{@{}lccc@{}}
        \toprule
        \textbf{Dataset}
        & $\mathbf{z}^{\mathrm{sh}},\mathbf{z}^{k},\Delta\mathbf{z}$
        & $\rho$
        & $\ell_{\mathrm{task}}$ \\
        \midrule
        BraTS2020 & Voxel-wise logits & Sigmoid & Dice+BCE \\
        CMU-MOSI & Scalar scores & Identity & MSE \\
        avMNIST & 10-class logits & Softmax & CE \\
        \bottomrule
    \end{tabular}
    \caption{Task-specific formulations of SAFE across the three datasets.}
    \label{tab:task_specific}
\end{table}

For BraTS2020, the sigmoid function is applied independently to the voxel-wise logits of each tumor region, and task supervision is provided by Dice and binary cross-entropy losses. For CMU-MOSI, the prediction scores represent continuous sentiment values and are optimized using MSE. For avMNIST, the prediction scores represent ten-class logits and are optimized using cross-entropy with categorical labels.

Despite these task-specific differences, the direction consistency constraint uses the shared prediction error $\mathbf{d}=\mathbf{p}^{\mathrm{sh}}-\mathbf{y}$ as a reference, where $\mathbf{p}^{\mathrm{sh}}=\mathrm{sg}[\rho(\mathbf{z}^{\mathrm{sh}})]$. Its negative direction, $\mathbf{y}-\mathbf{p}^{\mathrm{sh}}$, indicates how the shared prediction should be corrected toward the target.

For cross-entropy with softmax and binary cross-entropy with sigmoid, $\mathbf{p}^{\mathrm{sh}}-\mathbf{y}$ corresponds to the gradient with respect to the prediction logits, up to a positive reduction factor. For MSE, it is proportional to the gradient with respect to the continuous prediction scores. For the standard binary Dice loss, its gradient is also directionally consistent with $\mathbf{p}^{\mathrm{sh}}-\mathbf{y}$ at each coordinate. Therefore, although the exact gradient magnitudes vary across task losses, $\mathbf{p}^{\mathrm{sh}}-\mathbf{y}$ provides a common direction reference for identifying potentially harmful residual corrections across the considered tasks.

The direction consistency constraint thus regulates the corrective direction without requiring a task-specific gradient formulation, while the shared prediction lower-bound constraint evaluates the correction using the actual task loss.

\section{Computational Efficiency}

We compare \method{} with the task-agnostic methods ShaSpec~\cite{wang2023multi_10} and SimMLM~\cite{li2025simmlm_9}, as well as the segmentation-specific methods UniMRSeg~\cite{zhao2025unimrseg_35} and PASSION~\cite{shi2024passion_7}. Following the BraTS2020 experimental setting, we report the number of parameters and GFLOPs under the same input configuration.

\begin{table}[t]
    \centering
    \small
    \setlength{\tabcolsep}{2.0pt}
    \renewcommand{\arraystretch}{1.05}
    \begin{tabular}{@{}lccccc@{}}
        \toprule
        \textbf{Metric}
        & \textbf{SAFE}
        & \shortstack{\textbf{Sim-}\\\textbf{MLM}}
        & \shortstack{\textbf{Sha-}\\\textbf{Spec}}
        & \shortstack{\textbf{UniMR-}\\\textbf{Seg}}
        & \textbf{PASSION} \\
        \midrule
        Params. (M) & 152.693 & 124.789 & 187.708 & 91.444 & 34.894 \\
        GFLOPs      & 584.004 & 466.497 & 689.411 & 603.330 & 404.502 \\
        \bottomrule
    \end{tabular}
    \caption{Computational efficiency comparison on BraTS2020.}
    \label{tab:computational_efficiency}
\end{table}

As shown in Table~\ref{tab:computational_efficiency}, SAFE introduces additional parameters and computation because its fine-grained role decomposition employs separate shared and specific encoding and decoding pathways. Nevertheless, its computational cost remains comparable to existing methods: SAFE requires fewer parameters and GFLOPs than ShaSpec and fewer GFLOPs than UniMRSeg, although it is heavier than the more lightweight SimMLM and PASSION. Overall, SAFE achieves its role-asymmetric modeling with a moderate computational overhead rather than a substantially different complexity scale.

\section{Ablation of Reliable Fusion}
\label{sec:reliable_fusion_ablation}

To further investigate the contribution of each component in shared-guided reliable fusion, we conduct a detailed ablation study on BraTS2020. Starting from Variant C in Table 3 of the main paper, which directly averages the shared and specific predictions, we introduce shared-guided gating and progressively incorporate the direction consistency constraint $\mathcal{L}_{\mathrm{dir}}$ and the shared prediction lower-bound constraint $\mathcal{L}_{\mathrm{lower}}$.

\begin{table}[t]
    \centering
    \small
    \setlength{\tabcolsep}{4pt}
    \renewcommand{\arraystretch}{1.1}
    \begin{tabular}{@{}lcccc@{}}
        \toprule
        \textbf{Fusion strategy}
        & \textbf{WT}
        & \textbf{TC}
        & \textbf{ET}
        & \textbf{Avg.} \\
        \midrule
        Direct averaging
        & 86.53 & 77.35 & 58.94 & 74.27 \\
        Gate only
        & 86.94 & 77.87 & 60.33 & 75.05 \\
        Gate + $\mathcal{L}_{\mathrm{dir}}$
        & 87.21 & 79.14 & 62.28 & 76.21 \\
        Gate + $\mathcal{L}_{\mathrm{lower}}$
        & 87.01 & 78.49 & 60.75 & 75.42 \\
        Full SAFE
        & \textbf{87.71} & \textbf{79.90}
        & \textbf{62.91} & \textbf{76.84} \\
        \bottomrule
    \end{tabular}
    \caption{Ablation of reliable fusion on BraTS2020. Dice scores (\%) are averaged over all 15 non-empty modality subsets. Avg. denotes the mean Dice across the three tumor regions.}
    \label{tab:reliable_fusion_ablation}
\end{table}

As shown in Table~\ref{tab:reliable_fusion_ablation}, introducing shared-guided gating improves the mean Dice from 74.27\% to 75.05\%, demonstrating the benefit of selectively incorporating modality-specific predictions rather than directly averaging them. Further introducing $\mathcal{L}_{\mathrm{dir}}$ or $\mathcal{L}_{\mathrm{lower}}$ improves the mean Dice to 76.21\% and 75.42\%, respectively. The direction consistency constraint contributes a larger improvement by explicitly encouraging corrective directions, while the lower-bound constraint provides complementary supervision by discouraging corrections that degrade the shared prediction. Combining both constraints achieves the best performance across all three tumor regions, with a mean Dice of 76.84\%. These results demonstrate the complementary roles of the two reliability constraints in shared-guided residual fusion.

\section{Analysis of Reliability Scores}
\label{sec:reliability_analysis}

To examine the behavior of the shared-guided gate, we analyze the learned reliability scores on BraTS2020. The reliability scores $g^k$ have a mean and standard deviation of $0.5317\pm0.3725$, with an observed range of $[0.0109, 0.9929]$. This broad distribution indicates that the gate adaptively adjusts the contributions of modality-specific predictions rather than uniformly incorporating or suppressing them.

To further assess whether $g^k$ reflects correction reliability, we compute the Spearman rank correlation between $g^k$ and the corresponding per-modality correction benefit, obtaining a mean correlation of $0.338$, with all correlation estimates being positive. This positive association suggests that more beneficial modality-specific corrections tend to receive higher reliability scores, supporting the interpretation of $g^k$ as a reliability indicator.

\section{Visualization of Segmentation Results}
\label{sec:qualitative_all_subsets}

\begin{figure*}[!t]
    \centering
    \includegraphics[width=0.88\textwidth]
    {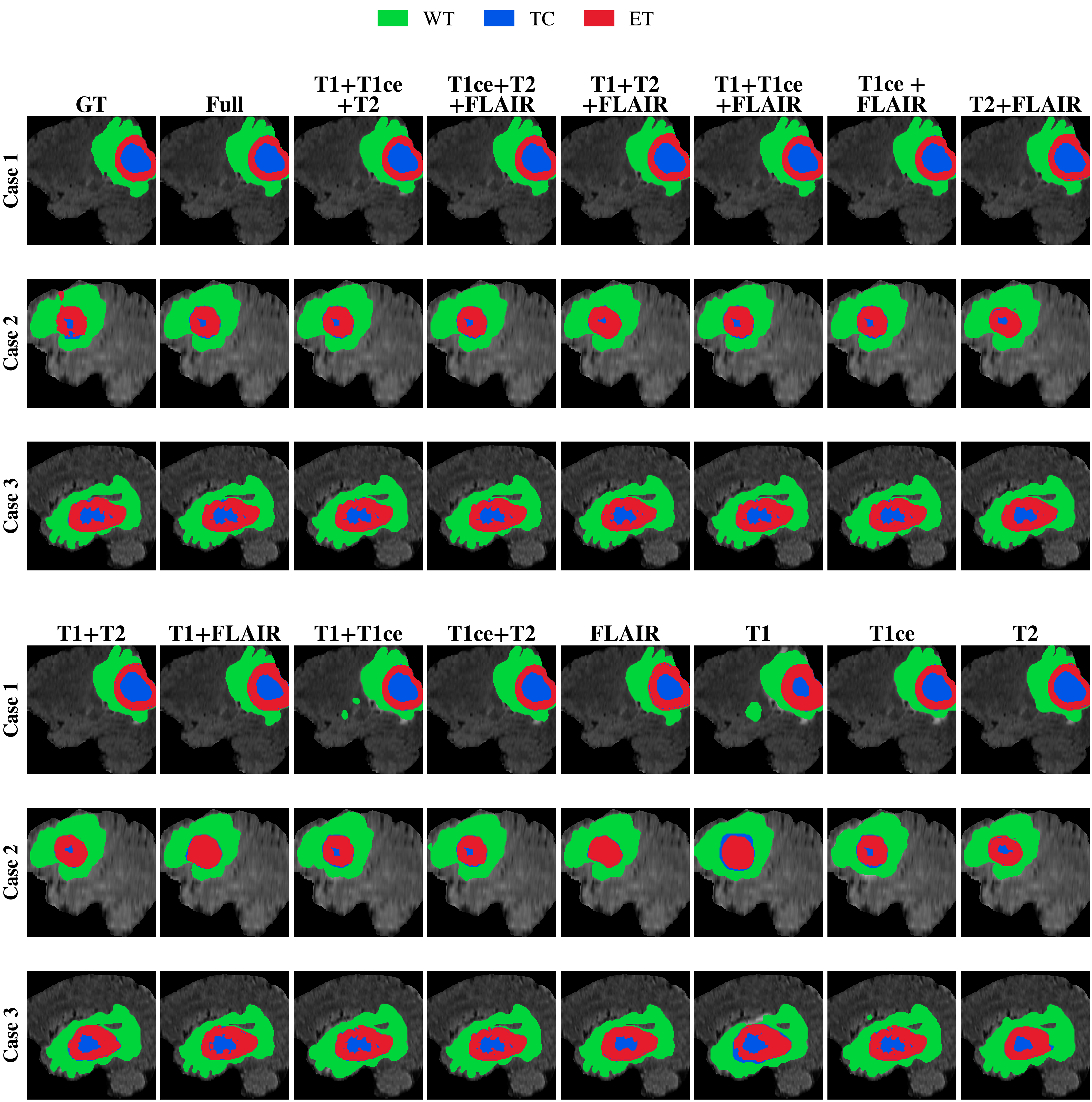}
    \caption{
    Visualization of SAFE segmentation results on three BraTS2020 test cases
    under all 15 non-empty modality subsets. GT denotes the ground truth, and  Full denotes the complete-modality setting. The remaining columns indicate the available MRI modalities for each prediction. WT, TC, and ET are overlaid in green, blue, and red, respectively. The same axial slice is shown for each case across all modality settings.
    }
    \label{fig:qualitative_all_subsets}
\end{figure*}

Figure~\ref{fig:qualitative_all_subsets} visualizes the segmentation results of SAFE for three BraTS2020 test cases under all 15 non-empty modality subsets. Across diverse missing patterns, SAFE consistently preserves the overall tumor location and the structural organization of the WT, TC, and ET regions. The predictions remain visually stable from single-modality inputs to the full-modality setting, demonstrating that the model maintains a robust segmentation basis despite substantial changes in modality availability. Although minor variations in local boundaries and small regions can be observed under some severely incomplete settings, the overall tumor structures remain largely consistent with the ground truth. These results qualitatively support the stability of SAFE across arbitrary non-empty modality subsets.

\section{Qualitative Analysis of SAFE}
\label{sec:qualitative_residual}

\begin{figure*}[!t]
    \centering
    \includegraphics[width=0.92\textwidth]
    {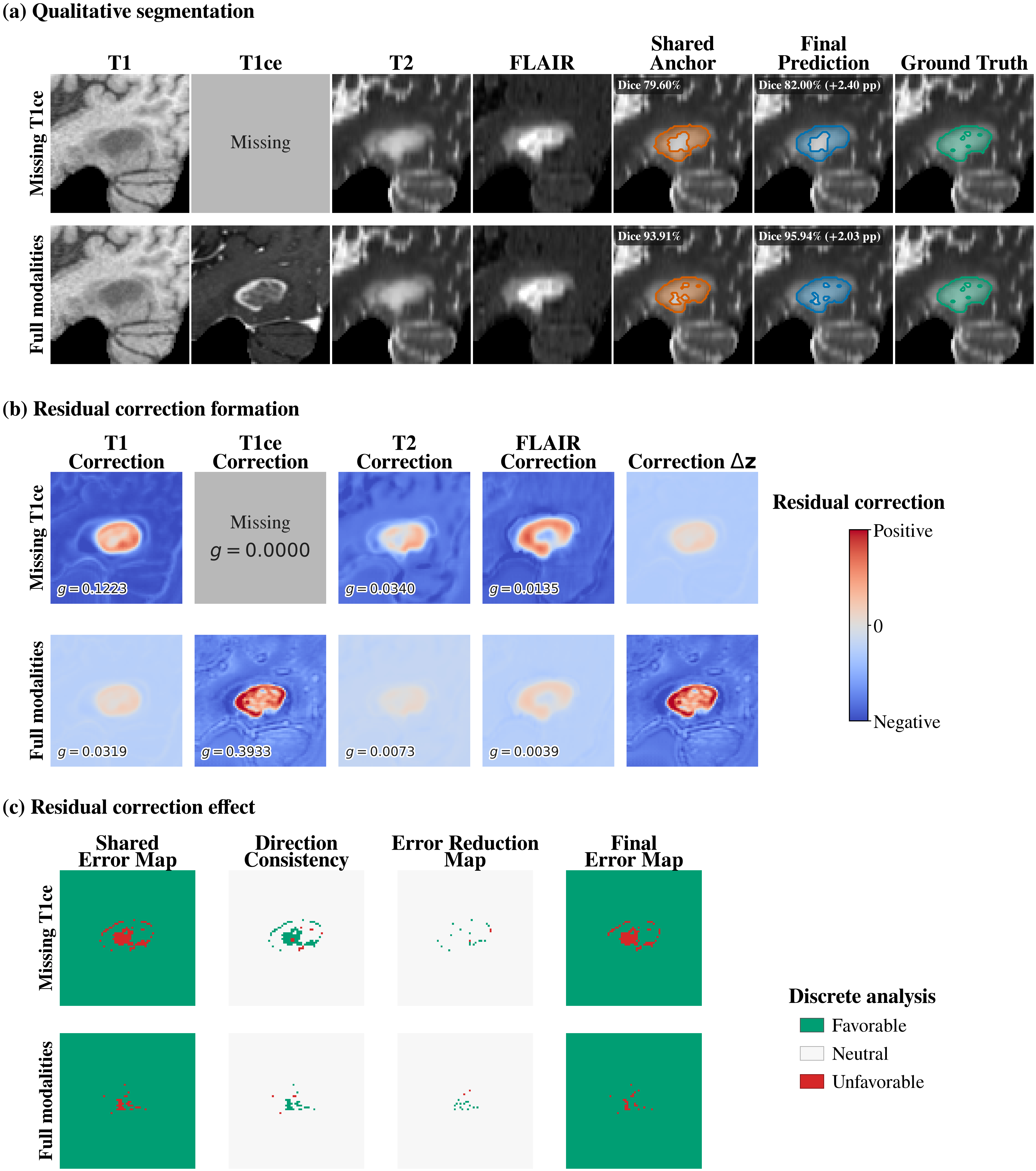}
    \caption{
    Qualitative analysis of SAFE on BraTS2020 for the enhancing tumor (ET) region. The same test subject and axial slice are shown under the T1ce-missing setting (top row) and the full-modality setting (bottom row). 
    \textbf{(a) Qualitative segmentation} compares the shared prediction anchor and final prediction with the ground truth. The reported values are slice-wise Dice scores, with improvements over the shared anchor shown in parentheses.
    \textbf{(b) Residual correction formation} shows the gated modality-specific corrections and their aggregation $\Delta\mathbf{z}$. Gate values are displayed in the corresponding panels, and the missing-modality correction is suppressed. Warm and cool colors indicate positive and negative changes to the ET logit, respectively. 
    \textbf{(c) Residual correction effect} shows the shared error, direction consistency, error reduction, and final error maps. Green, gray, and red indicate favorable, neutral, and unfavorable outcomes, respectively, according to the definition of each map.
    }
    \label{fig:qualitative_residual}
\end{figure*}

Figure~\ref{fig:qualitative_residual} provides a qualitative analysis of SAFE on the enhancing tumor (ET) region of BraTS2020. We visualize the same test subject and axial slice under the T1ce-missing and full-modality settings to examine the stability of the shared prediction anchor, the allocation of modality-specific reliability weights, and the effect of the resulting residual correction.

\paragraph{Segmentation quality.}
As shown in Figure~\ref{fig:qualitative_residual}(a), the shared prediction anchor retains a reasonable localization of the ET region even when T1ce, which provides particularly informative enhancement cues for ET delineation, is unavailable. Reliable residual correction improves the slice-wise Dice from 79.60\% to 82.00\%, corresponding to a gain of 2.40 percentage points. With all modalities available, the final prediction similarly improves the shared anchor from 93.91\% to 95.94\%. These results illustrate that the shared branch provides a stable predictive basis under modality missingness, while the specific corrections can further refine the segmentation in both incomplete and complete settings.

\paragraph{Reliability-aware correction formation.}
Figure~\ref{fig:qualitative_residual}(b) visualizes the gated modality-specific corrections $g^k\mathbf{z}^k$ and their aggregation $\Delta\mathbf{z}=\sum_k g^k\mathbf{z}^k$. The learned gates allocate correction weights according to the reliability, relevance and availability of the modality-specific evidence. Under the full-modality setting, T1ce receives the highest gate value of $0.3933$, consistent with its strong enhancement information for the ET region, whereas the corrections from T1, T2, and FLAIR receive substantially smaller weights. When T1ce is missing, its correction is completely suppressed by setting its gate to zero, and T1 receives the largest weight among the remaining modalities. Nevertheless, all observed corrections remain conservatively weighted, preventing the model from indiscriminately amplifying less informative evidence to compensate for the missing T1ce modality. Moreover, the remaining modalities do not exhibit an abrupt or excessive redistribution of their gate values. This behavior demonstrates the stability of the shared and specific representations across missing patterns, enabling the gate to adjust modality-specific contributions in a controlled manner.

\paragraph{Effect of residual correction.}
Figure~\ref{fig:qualitative_residual}(c) analyzes how the aggregated correction changes the shared prediction. The shared and final error maps compare the thresholded shared and final predictions with the ground truth at each pixel. In these maps, favorable and unfavorable pixels correspond to correct and erroneous predictions, respectively.

The direction consistency map is determined by the sign of 
$-\mathbf{d}\odot\Delta\mathbf{z}$, where $\mathbf{d}=\mathbf{p}^{\mathrm{sh}}-\mathbf{y}$. A favorable pixel indicates that the correction acts in the direction opposite to the shared prediction error, whereas an unfavorable pixel indicates that it reinforces the error. The error reduction map visualizes the reduction in prediction error after residual correction. Favorable and unfavorable pixels therefore indicate reduced and increased errors after residual correction, respectively. Neutral pixels indicate an unchanged or negligible effect.

For both modality settings, most non-neutral pixels in the direction consistency map are favorable, indicating that the learned correction predominantly acts against the shared prediction error. In the error reduction map, pixels with reduced errors also clearly outnumber those with newly increased errors. Consequently, the final error maps contain fewer erroneous pixels than the corresponding shared error maps. These observations qualitatively support the effectiveness of the direction consistency constraint in supervising corrective directions and the shared prediction lower-bound constraint in discouraging residual fusion that degrades the shared prediction anchor.

\end{document}